\documentclass[10pt,letterpaper,twocolumn]{article}

\usepackage[left=0.68in,right=0.68in,top=0.75in,bottom=0.75in,columnsep=12pt]{geometry}
\usepackage{times}
\usepackage{amsmath,amssymb,amsthm}
\usepackage{array}
\usepackage[caption=false,font=footnotesize,labelfont=rm,textfont=rm]{subfig}
\usepackage{stfloats}
\usepackage{url}
\usepackage{graphicx}
\usepackage{cite}
\usepackage{booktabs}
\usepackage{placeins}
\usepackage{authblk}
\usepackage[hidelinks]{hyperref}

\graphicspath{{figures/}}

\newtheorem{theorem}{Theorem}
\newtheorem{proposition}{Proposition}
\newtheorem{corollary}{Corollary}

\begin{document}

\title{A Lag--Variance Criterion for Target Network Shaping: From Linear Critic--Target Dynamics to Deep Reinforcement Learning}

\author[1,2]{Hai-Feng Tang\thanks{E-mail: \texttt{haifengtang1103@163.com}}}
\author[1,2]{Bin Zhou\thanks{Corresponding author. E-mail: \texttt{binzhou@hit.edu.cn}; \texttt{binzhou@gmail.com}}}
\author[3]{Zhao-Yan Li\thanks{E-mail: \texttt{lizhaoyan@hit.edu.cn}}}
\affil[1]{Center for Control Theory and Guidance Technology, Harbin Institute of Technology, Harbin 150001, China}
\affil[2]{National Key Laboratory of Complex System Control and Intelligent Agent Cooperation, Harbin Institute of Technology, Harbin 150001, China}
\affil[3]{School of Mathematics, Harbin Institute of Technology, Harbin 150001, China}
\date{}

\maketitle

\begin{abstract}
Target networks stabilize bootstrapped reinforcement learning, 
but standard exponential moving average (EMA) updates use a single rate 
to control both tracking lag and disturbance transmission. 
We study a filtered lead--lag (FLL) family with an explicit lead gain 
and formulate a lag--variance criterion combining drift tracking error with disturbance transmission. 
For sinusoidal drift, the objective is strictly convex under nondegenerate conditions.
For fixed spectral shapes with power away from DC, we derive an analytical gain law with three regimes: 
maximum admissible lead under weak disturbance, an interior gain at intermediate levels, 
and the base EMA when disturbance dominates.
We also derive explicit coefficients for white disturbances. 
Then we evaluate these predictions using coupled linear analysis, detached replay without learning feedback, 
and calibrated twin delayed deep deterministic policy gradient (TD3) interventions.
An oracle gain sweep reduced the coupled spectral radius in 99.6\% of 1500 synthetic systems. 
Return comparisons showed no consistent advantage for safeguarded FLL over EMA matched in nominal DC delay.
These results provide a spectral framework for analyzing and selecting target network updates.
\end{abstract}


\section{Introduction}\label{sec:intro}

Bootstrapped reinforcement learning (RL)
uses existing value estimates to construct the targets
for subsequent updates. Target networks separate the
parameters used to construct these targets from the online
parameters being learned. DQN uses periodic copies of
the online network~\cite{mnih2015}, whereas
DDPG~\cite{lillicrap2016}, TD3~\cite{fujimoto2018},
and SAC~\cite{haarnoja2018} use soft updates based on an
exponential moving average (EMA). Averaging attenuates
rapid parameter variations, but it also delays the
incorporation of new information. Increasing the update
rate reduces this delay while weakening the smoothing
of stochastic variations. Target updates therefore involve
a tradeoff between following changes in the online network
and suppressing disturbances.

Understanding this tradeoff builds on the analysis of
learning dynamics. Classical foundations include trajectory
averaging~\cite{polyak1992}, stochastic approximation on
two time scales~\cite{borkar1997}, and time scale separation
in actor--critic methods~\cite{konda1999}. Linear temporal
difference (TD) analyses establish convergence,
approximation error bounds, and finite sample
guarantees~\cite{tsitsiklis1997,bhandari2021td}.
Related work in adaptive optimal control studies
initialization, convergence, and implementation using
system data, including modified $\lambda$-policy iteration
for unknown linear systems~\cite{10051635}.
For target networks specifically, Lee and
He~\cite{lee2019target} analyze averaging, double,
and periodic TD. Zhang \emph{et al.}~\cite{zhang2021}
and Chen \emph{et al.}~\cite{chen2023target} establish
guarantees for methods combining targets with additional
stabilization mechanisms. Fellows
\emph{et al.}~\cite{fellows2023} connect stabilization
to the conditioning of the TD update Jacobian.
Analyses of two time scales~\cite{carvalho2020q},
update schedules~\cite{lee2026}, and matrix
splitting~\cite{wu2025matrix} further characterize
linear learning dynamics, while Ke
\emph{et al.}~\cite{ke2026gntd} develop Gauss--Newton
TD learning with nonlinear approximation.
These results establish a theoretical basis for
investigating how the target mechanism should be designed.

Practical designs adjust both the update rule and the
information used to construct targets. Student $t$
updates suppress parameter changes inconsistent with
recent history~\cite{kobayashi2021}, and proximal
penalties constrain online updates toward target
parameters~\cite{asadi2022faster}.
Averaged-DQN~\cite{anschel2017} and ensemble TD
methods~\cite{liang2022reducing} reduce variability
through multiple predictions.
Wu \emph{et al.}~\cite{wu2020triplet} combine three
target critics with averaging of previous target values
to reduce estimation bias and update errors.
Double Q-learning separates action selection from
evaluation~\cite{hasselt2010double}, while multistate
TD targets incorporate estimates from multiple
subsequent states~\cite{wang2025mstd}.
Other methods regulate changes in value
predictions~\cite{piche2023,asadi2024}, select among
candidate targets~\cite{vincent2025}, or modify the
separation between online and target
networks~\cite{kim2019deepmellow,bhatt2024,
vincent2026bridging,hendawy2026minto}.
These approaches offer several ways to modify target
construction. Within methods that retain parameter
averaging, the temporal response of the averaging
mechanism provides a further design variable.

One way to adjust this response is to use historical
parameter changes to compensate for tracking delay.
Fellows \emph{et al.}~\cite{fellows2023} investigate
periodic target updates with momentum based on
historical online parameter differences.
Related lag corrections appear in double exponential
moving averages (DEMA) and triple exponential moving
averages~\cite{peleg2024}. Bias corrected exponential
moving averaging also reduces lag in iterate averaging
under an Ornstein--Uhlenbeck model~\cite{block2025bema}.
These constructions motivate introducing an explicit
lead gain to control the contribution of historical
changes. Such compensation modifies both the tracking
response and the transmission of disturbances.
Its gain must therefore be chosen by accounting for
both effects, including how disturbances are distributed
across frequencies.

A frequency description provides a way to quantify
these effects. Control analyses connect algorithm
parameters with stability and convergence through
integral quadratic constraints~\cite{lessard2016},
dissipativity~\cite{hu2017}, and continuous-time
models~\cite{su2016}. Studies of accelerated optimization
relate convergence speed to noise
amplification~\cite{mohammadi2021robustness}, while
momentum can be interpreted through its filtering
properties~\cite{li2025}.
Feedback optimization~\cite{chen2024} and analyses of
Adam under changing RL objectives~\cite{ellis2024adam}
further illustrate the importance of update dynamics.
For target networks, Weissmann
\emph{et al.}~\cite{weissmann2026} characterize the
bias--variance tradeoff induced by periodic updates.
These perspectives motivate evaluating a target filter
through its responses to drift and disturbances.
The resulting design questions are how to combine
the two costs, how spectral shape and disturbance
power determine the preferred lead gain, and how
the resulting filter compares with EMA at the same
DC delay.

In this article, we address these questions within a
filtered lead--lag (FLL) family that augments EMA
with a branch driven by smoothed parameter increments
and contains DEMA as a special case.
We formulate a lag--variance criterion under sinusoidal
drift and locally stationary disturbances, using the
input spectrum to quantify output disturbance power.
The affine dependence of the uncapped transfer function
on lead gain allows us to derive the constrained optimum
and analytical comparisons with EMA at matched DC delay.
We examine the predictions through coupled linear systems,
offline replay with prescribed disturbances, and calibrated
interventions during learning. Return comparisons against
EMA matched in nominal DC delay and safeguard diagnostics
then assess the practical implementation.
Throughout the article, FLL denotes the uncapped linear
filter family, and lead--lag target network (LLTN)
denotes its safeguarded RL implementation.

The main contributions are as follows:
\begin{enumerate}
\item We formulate a lag--variance criterion that combines
drift tracking error with disturbance transmission weighted
by the input spectrum, providing a quantitative basis
for evaluating lead gain within the FLL family.

\item We establish strict convexity under nondegenerate
conditions and derive a gain law with three regimes
for each fixed normalized disturbance spectrum with
nonzero power away from DC. As disturbance power
increases, the optimal gain moves from maximum
admissible lead, through an interior solution,
to the EMA boundary. We obtain explicit white
disturbance coefficients and characterize transfer
equivalence and white disturbance transmission
relative to EMA at matched DC delay.

\item We connect the filter analysis to learning through
coupled linear systems, detached replay, and calibrated
disturbance interventions. Tests with finite Markov chains
and increment smoothing examine the coupled dynamics,
while safeguard diagnostics and return comparisons
assess the practical updater.
\end{enumerate}

The remainder of this article is organized as follows.
Section~\ref{sec:filtering} presents the target update dynamics and
implementation. Section~\ref{sec:criterion} develops the lag--variance
analysis and optimal gain law. Section~\ref{sec:experimental-design} presents the
experimental evaluation, with settings and results organized
by experiment. Section~\ref{sec:discussion-conclusion} concludes the article.

\section{Target Network Dynamics and Implementation}\label{sec:filtering}

Let $\theta_k$ and $\bar{\theta}_k$ denote the online and
target critic parameters at target update tick $k$.
Because the same linear recursion applies to each coordinate,
we analyze the uncapped mapping from online to target parameters through
$H(z)=\bar{\varTheta}(z)/\varTheta(z)$.
This description treats the online trajectory as the filter
input. We analyze coupled learning dynamics and practical
safeguards separately below.

\subsection{EMA as a Target Filter}\label{sec:ema}

The standard soft target update is
\begin{equation}
\bar{\theta}_k
=
(1-\tau)\bar{\theta}_{k-1}+\tau\theta_k,
\qquad 0<\tau\leq1.
\label{eq:ema}
\end{equation}
With $p=1-\tau$, the zero-state transfer function is
\begin{equation}
H_{\mathrm{EMA}}(z)=\frac{\tau}{1-pz^{-1}}.
\label{eq:ema-transfer}
\end{equation}
The filter has unit DC gain. At low frequencies,
\[
1-p\mathrm{e}^{-\mathrm{j}\omega}
=
\tau+jp\omega+O(\omega^2),
\]
which gives
\[
H_{\mathrm{EMA}}(\mathrm{e}^{\mathrm{j}\omega})
=
1-\mathrm{j}\frac{p}{\tau}\omega+O(\omega^2).
\]
The DC group delay is therefore
\begin{equation}
g_{\mathrm{EMA}}(0)
=
-\left.
\frac{\mathrm{d}\,\arg H_{\mathrm{EMA}}(\mathrm{e}^{\mathrm{j}\omega})}{\mathrm{d}\omega}
\right|_{\omega=0}
=
\frac{p}{\tau}=\frac{1}{\tau}-1.
\label{eq:ema-delay}
\end{equation}
Decreasing $\tau$ strengthens smoothing and increases
low-frequency tracking delay. A single parameter therefore
controls both effects.

\begin{figure}[!b]
\centering
\subfloat[]{%
    \includegraphics[width=\columnwidth]{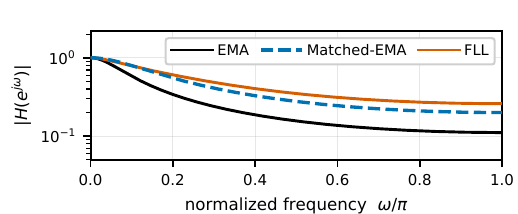}%
    \label{fig:fig1a_mag}%
}

\subfloat[]{%
    \includegraphics[width=\columnwidth]{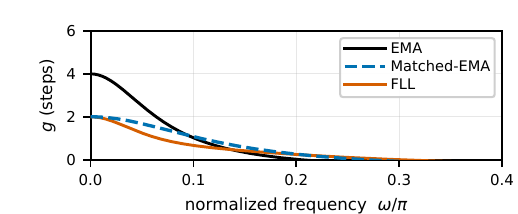}%
    \label{fig:fig1b_delay}%
}
\caption{Frequency responses of EMA, FLL, and the
lag-matched EMA($\tau'$=1/3) for $\tau=0.2$, $\beta_d=0.5$, and
$\kappa=0.5$. (a) Magnitude response. (b) Group delay.
The matched EMA has the same DC delay as the FLL but a
different off-DC response.}
\label{fig:fig1}
\end{figure}

\subsection{Filtered Lead--Lag Dynamics}\label{sec:fll}

FLL adds a smoothed online parameter increment:
\begin{align}
\bar{\theta}_k
&=
p\bar{\theta}_{k-1}
+\tau\theta_k+\kappa p d_k,
\label{eq:fll}\\
d_k
&=
\beta_d d_{k-1}
+(1-\beta_d)(\theta_k-\theta_{k-1}),
\label{eq:fll_d}
\end{align}
where $\kappa\geq0$ controls lead correction and
$0\leq\beta_d<1$ smooths the increment.
At $\kappa=0$, the recursion reduces to EMA.

Unlike the periodic target update with momentum
examined by Fellows \emph{et al.}~\cite{fellows2023},
FLL combines a soft target update with recursively
smoothed online parameter increments.
The filter representation below supports the analysis
in Section~\ref{sec:criterion}, which derives the gain
law within the FLL family, its dependence on the
disturbance spectrum, boundary thresholds, and explicit
white disturbance coefficients.

Under zero initial conditions,
\[
\frac{D(z)}{\varTheta(z)}
=
\frac{(1-\beta_d)(1-z^{-1})}
{1-\beta_d z^{-1}},
\]
and substitution into the target recursion gives
\begin{equation}
H_{\mathrm{FLL}}(z;\kappa)=A(z)+\kappa B(z),
\label{eq:fll_h}
\end{equation}
with $A=H_{\mathrm{EMA}}$ and
\begin{equation}
B(z)=
\frac{p(1-\beta_d)(1-z^{-1})}
{(1-pz^{-1})(1-\beta_d z^{-1})}.
\label{eq:B}
\end{equation}
Equivalently,
\begin{equation}
H_{\mathrm{FLL}}(z;\kappa)
=
\frac{\tau(1-\beta_d z^{-1})
+\kappa p(1-\beta_d)(1-z^{-1})}
{(1-pz^{-1})(1-\beta_d z^{-1})}.
\label{eq:fll-rational}
\end{equation}
Because $B(1)=0$, lead correction preserves unit DC gain.
The affine dependence on $\kappa$ yields the quadratic
objective analyzed in Section~\ref{sec:criterion}.

Before possible pole--zero cancellation, the numerator zero is
\[
z_0=
\frac{\tau\beta_d+\kappa p(1-\beta_d)}
{\tau+\kappa p(1-\beta_d)}.
\]
For $\kappa=0$, the factor $1-\beta_d z^{-1}$ cancels,
recovering the EMA transfer function.

The family also contains DEMA as a special case.
For the uncapped filter under zero initial conditions,
setting $\beta_d=p$ in Eq.~\eqref{eq:B} gives
$B(z)=A(z)-A(z)^2$, hence
\[
H_{\mathrm{FLL}}(z;\kappa)
=(1+\kappa)A(z)-\kappa A(z)^2.
\]
At $\kappa=1$, this becomes $2A(z)-A(z)^2$,
the transfer function of DEMA~\cite{peleg2024}.

\subsection{DC Delay and the Lag-Matched Baseline}\label{sec:matched}

For fixed $\tau>0$ and $\beta_d<1$,
\[
A(\mathrm{e}^{\mathrm{j}\omega})
=
1-\mathrm{j}\frac{p}{\tau}\omega+O(\omega^2),
\qquad
B(\mathrm{e}^{\mathrm{j}\omega})
=
\mathrm{j}\frac{p}{\tau}\omega+O(\omega^2).
\]
Hence
\[
H_{\mathrm{FLL}}(\mathrm{e}^{\mathrm{j}\omega};\kappa)
=
1-\mathrm{j}\frac{p(1-\kappa)}{\tau}\omega+O(\omega^2),
\]
so
\begin{equation}
g_{\mathrm{FLL}}(0)=\frac{p(1-\kappa)}{\tau}.
\label{eq:fll-delay}
\end{equation}
The DC delay is independent of $\beta_d$, although
the off-DC response depends on it.

To compare lead shaping with a faster target update,
choose an EMA rate satisfying
$g_{\mathrm{EMA}}(0;\tau')=g_{\mathrm{FLL}}(0)$:
\begin{equation}
\tau'=\frac{\tau}{1-p\kappa}.
\label{eq:tau_matched}
\end{equation}
For $0\leq\kappa\leq1$, $\tau\leq\tau'\leq1$.
Matching DC delay leaves the response away from DC
undetermined. The following proposition gives an exact
comparison and identifies when the transfer functions
coincide.

\begin{proposition}
\label{prop:matched-shape}
Let $0<\tau<1$, $p=1-\tau$, $0\leq\beta_d<1$,
and $0\leq\kappa\leq1$.
For the uncapped FLL transfer function, define
\[
\begin{aligned}
D_{\mathrm M}(z;\kappa)
&=1-p\kappa-p(1-\kappa)z^{-1},\\
\chi(\kappa)&=p-\beta_d-\kappa p(1-\beta_d).
\end{aligned}
\]
The EMA with the matched rate in
Eq.~\eqref{eq:tau_matched} has transfer function
$H_{\mathrm M}(z;\kappa)=\tau/D_{\mathrm M}(z;\kappa)$,
and
\begin{equation}
\begin{aligned}
&H_{\mathrm{FLL}}(z;\kappa)-H_{\mathrm M}(z;\kappa)\\
&\quad=
\frac{\kappa p\chi(\kappa)(1-z^{-1})^2}
{(1-pz^{-1})(1-\beta_d z^{-1})D_{\mathrm M}(z;\kappa)}.
\end{aligned}
\label{eq:matched-transfer-difference}
\end{equation}
Thus the difference is $O(\omega^2)$ as
$z=\mathrm{e}^{\mathrm{j}\omega}\to1$.
For $\kappa>0$, the transfer functions are identical
if and only if $p>\beta_d$ and
\begin{equation}
\kappa=\kappa_{\mathrm{eq}}
=\frac{p-\beta_d}{p(1-\beta_d)}\in(0,1].
\label{eq:matched-equivalence-gain}
\end{equation}
At $\kappa=0$, both reduce to the base EMA.
\end{proposition}
See Appendix~\ref{app:matched-comparison} for the proof.

For $\tau=0.2$ and $\beta_d=0.5$, the two filters have
a DC delay of two ticks at $\kappa=0.5$, compared with
four ticks for base EMA (Fig.~\ref{fig:fig1}).
At $\kappa=0.75$, their complete transfer functions
coincide.

The matched EMA rate is determined by the DC group
delay of the uncapped FLL model.

\subsection{Coupled Critic--Target Dynamics}\label{sec:coupled}

The target affects future online updates, so filter
stability alone does not determine the stability of
the coupled learner.
For a linear critic update, or a local perturbation model
whose state closes on the online and target parameters,
write
\[
\delta\theta_{k+1}
=
J_t\delta\theta_k+J_b\delta\bar{\theta}_k.
\]
For an expected linear semi-gradient TD update,
\begin{equation}
\theta_{k+1}
=\theta_k+\alpha
\bigl(b-C\theta_k+G\bar\theta_k\bigr),
\label{eq:linear_td_update}
\end{equation}
the local transition blocks are
\begin{equation}
J_t=I-\alpha C,\qquad J_b=\alpha G.
\label{eq:linear_td_blocks}
\end{equation}
Here $\alpha$ is the critic learning rate, and $n$
is the dimension of each critic parameter vector.
The matrices $C$ and $G$ are the feature covariance
and discounted successor-feature cross-covariance,
respectively, and $b$ is the reward-feature moment.
For a finite Markov chain, $C=\varPhi^\top D\varPhi$ and
$G=\gamma\varPhi^\top DP_{\mathrm{MC}}\varPhi$, where $\varPhi$ is the feature matrix,
$D$ is the diagonal matrix of stationary probabilities,
$P_{\mathrm{MC}}$ is the transition matrix, and $\gamma$ is the discount factor.
Translating the affine recursion to its fixed point
removes the reward term from the perturbation dynamics,
so the spectral radius depends on the transition blocks
rather than on the fixed-point location.

In the unsmoothed case $\beta_d=0$, the target update
uses the new increment $\theta_{k+1}-\theta_k$.
Let $a_\kappa=\tau+\kappa p$ and
$x_k=[\delta\theta_k^\top,\delta\bar{\theta}_k^\top]^\top$.
Then
\begin{equation}
x_{k+1}=A_{\mathrm{LL}}x_k,
\qquad
A_{\mathrm{LL}}
=
\begin{bmatrix}
J_t & J_b\\
a_\kappa J_t-\kappa pI & pI+a_\kappa J_b
\end{bmatrix}.
\label{eq:joint-dynamics}
\end{equation}
The linear system is asymptotically stable when
$\rho(A_{\mathrm{LL}})<1$.

For $\beta_d>0$, retain the increment filter state and
apply the updates in this order:
\begin{equation}
\begin{aligned}
\delta\theta_{k+1}
&=J_t\delta\theta_k+J_b\delta\bar\theta_k,\\
\delta d_{k+1}
&=\beta_d\delta d_k
 +(1-\beta_d)
   (\delta\theta_{k+1}-\delta\theta_k),\\
\delta\bar\theta_{k+1}
&=p\delta\bar\theta_k
 +\tau\delta\theta_{k+1}
 +\kappa p\,\delta d_{k+1}.
\end{aligned}
\label{eq:smoothed_coupled_recursion}
\end{equation}
This recursion defines a $3n$-dimensional transition on
$[\delta\theta_k^\top,
\delta\bar\theta_k^\top,\delta d_k^\top]^\top$.

The coupled transition map characterizes how perturbations
evolve through critic and target feedback.
Section~\ref{sec:criterion} examines the complementary
tradeoff between tracking error and disturbance transmission
for a prescribed input spectrum.
The two analyses address distinct objectives.

\subsection{Safeguarded RL Implementation}\label{sec:safeguard}

To limit the magnitude of lead correction during learning,
we introduce a safeguard for the FLL update.

The nominal lead correction is
$c_k=\kappa p d_k$.
When necessary, a safeguard rescales this vector
to satisfy
\begin{equation}
\|c_k^{\mathrm{safe}}\|_2
\leq
c_{\max}\tau\|\theta_k-\bar{\theta}_{k-1}\|_2,
\label{eq:lead-cap}
\end{equation}
while preserving its direction.
The target update then uses $c_k^{\mathrm{safe}}$
in place of the nominal correction.
For a zero nominal correction, the safeguarded
correction is also zero.

When the cap is active, the FLL update becomes nonlinear,
so the transfer function results apply to the uncapped
model. The EMA baseline matches this model's DC group
delay, while the realized tracking delay of the
safeguarded FLL update may differ.

\section{Lag--Variance Analysis and Optimal Gain}\label{sec:criterion}

\subsection{Tracking Cost and Spectral Disturbance Gain}\label{sec:decomp}

We model the local filter input as
$\theta_k=s_k+\epsilon_k$, where
$s_k=A_s\cos(\omega_s k+\phi)$, with
$A_s>0$ and $0<\omega_s<\pi$, represents drift
and $\epsilon_k$ is a zero-mean wide-sense stationary
disturbance. This surrogate with sinusoidal drift separates tracking
error from disturbance transmission. It is an analytical
input model; it is not an identified model of the full
training process. The decomposition into drift and
stationary fluctuations follows the stochastic-approximation
perspective~\cite{borkar2000}, which does not
prescribe the specific sinusoidal form.
We write the disturbance spectrum as
$S_\epsilon(\omega)=\sigma_\epsilon^2\varPhi_\epsilon(\omega)$,
where $\varPhi_\epsilon\geq0$ and
$(2\pi)^{-1}\int_{-\pi}^{\pi}\varPhi_\epsilon(\omega)\,\mathrm{d}\omega=1$.
Let $\sigma_d^2=\sigma_\epsilon^2/A_s^2$.

Define the tracking cost, disturbance gain, and combined
objective as
\begin{align}
T(\kappa,\omega_s)
&=
\frac12
|H_{\mathrm{FLL}}(\mathrm{e}^{\mathrm{j}\omega_s};\kappa)-1|^2,
\label{eq:T}\\
V_\varPhi(\kappa)
&=
\frac{1}{2\pi}\int_{-\pi}^{\pi}
|H_{\mathrm{FLL}}(\mathrm{e}^{\mathrm{j}\omega};\kappa)|^2
\varPhi_\epsilon(\omega)\,\mathrm{d}\omega,
\label{eq:Vphi}\\
J_\varPhi(\kappa;\sigma_d)
&=
T(\kappa,\omega_s)+\sigma_d^2V_\varPhi(\kappa).
\label{eq:Jphi}
\end{align}
For $0<\omega_s<\pi$, the tracking cost is the
long-run mean-square error of the deterministic
sinusoidal component, normalized by $A_s^2$.
It includes both magnitude and phase mismatch.
For a filter with unit DC gain,
$H(\mathrm{e}^{\mathrm{j}\omega})=1-jg(0)\omega+O(\omega^2)$, giving
\[
T(\kappa,\omega)
=
\frac12g(0)^2\omega^2+O(\omega^3).
\]
Thus lag dominates the tracking cost in the regime of slow drift.
For white disturbances, $\varPhi_\epsilon=1$,
$V_\varPhi=V=\|H_{\mathrm{FLL}}\|_2^2$,
and we write
\begin{equation}
J(\kappa;\sigma_d)=T(\kappa,\omega_s)+\sigma_d^2V(\kappa).
\label{eq:J}
\end{equation}

\subsection{Convexity and the Boundary Transition}\label{sec:transition}

Unless stated otherwise, the following results assume
$0<\tau<1$, $0\leq\beta_d<1$,
$0<\omega_s<\pi$, and $\sigma_d^2\geq0$.

Define the weighted inner product
\[
\begin{gathered}
\langle X,Y\rangle_\varPhi
=
\frac{1}{2\pi}\int_{-\pi}^{\pi}
X(\mathrm{e}^{\mathrm{j}\omega})Y^*(\mathrm{e}^{\mathrm{j}\omega})
\varPhi_\epsilon(\omega)\,\mathrm{d}\omega,\\
\|X\|_\varPhi^2=\langle X,X\rangle_\varPhi.
\end{gathered}
\]

\begin{theorem}
\label{thm:global}
For $0<\tau<1$, $0\leq\beta_d<1$,
 and $0<\omega_s<\pi$, the objective is strictly convex:
\begin{equation}
J_\varPhi''
=
|B(\mathrm{e}^{\mathrm{j}\omega_s})|^2
+
2\sigma_d^2\|B\|_\varPhi^2>0.
\label{eq:objective-curvature}
\end{equation}
Its minimizer on $[0,\kappa_{\max}]$ is
\[
\kappa^\star
=
\Pi_{[0,\kappa_{\max}]}
\left(-\frac{J_\varPhi'(0)}{J_\varPhi''}\right).
\]
Here $\kappa_{\max}>0$ is the admissible gain limit,
and $\Pi_{[0,\kappa_{\max}]}$ denotes projection
onto the feasible interval.
\end{theorem}

\begin{proof}
The affine filter representation gives
\[
T(\kappa)
=
T(0)+\kappa T'(0)
+\frac{\kappa^2}{2}|B(\mathrm{e}^{\mathrm{j}\omega_s})|^2
\]
and
\[
V_\varPhi(\kappa)
=
\|A\|_\varPhi^2
+2\kappa\operatorname{Re}\langle A,B\rangle_\varPhi
+\kappa^2\|B\|_\varPhi^2.
\]
The tracking curvature is positive because
$B(\mathrm{e}^{\mathrm{j}\omega_s})\neq0$ under the stated conditions.
Projecting the unique unconstrained stationary point
onto the feasible interval therefore gives the constrained
minimizer.
\end{proof}

At the EMA boundary, the objective derivative is
\[
J_\varPhi'(0)=T'(0)+\sigma_d^2V_\varPhi'(0).
\]
For FLL, the disturbance gain derivative is
\begin{equation}
V_\varPhi'(0)
=
\frac{1}{\pi}\int_{-\pi}^{\pi}
\varPsi(\omega)\varPhi_\epsilon(\omega)\,\mathrm{d}\omega,
\label{eq:Vphiprime}
\end{equation}
where
\begin{equation}
\varPsi(\omega)
=
\frac{\tau p(1-\beta_d^2)(1-\cos\omega)}
{|1-p\mathrm{e}^{\mathrm{j}\omega}|^2|1-\beta_d \mathrm{e}^{\mathrm{j}\omega}|^2}.
\label{eq:ABstar}
\end{equation}

\begin{proposition}
\label{prop:transition}
Under the same parameter conditions, $T'(0)<0$.
If the disturbance carries nonzero power away from DC,
then $V_\varPhi'(0)>0$. The optimum reaches the
EMA boundary at
\begin{equation}
\sigma_{d,\varPhi}^{\star2}
=
-\frac{T'(0)}{V_\varPhi'(0)}.
\label{eq:sdstarphi}
\end{equation}
Below this threshold, increasing lead from $\kappa=0$
decreases the objective. At or above the threshold, $\kappa=0$
is globally optimal on the nonnegative feasible interval.
\end{proposition}

\begin{proof}
The integrand $\varPsi$ is positive away from DC. The
tracking derivative is negative, as shown explicitly
below. The boundary slope therefore crosses zero once.
Strict convexity then makes this boundary condition
sufficient for global constrained optimality.
\end{proof}

\subsection{Gain Law and Specialization to White Disturbances}
\label{sec:global}

The affine dependence on lead gain yields an
optimum with three regimes for a fixed disturbance spectrum,
not only for white disturbances. We first state this
result for a prescribed spectrum and then give the explicit
white disturbance coefficients.

Let $c_s=\cos\omega_s$,
$D_p=1-2pc_s+p^2$, and
$D_\beta=1-2\beta_d c_s+\beta_d^2$.
The tracking derivatives are
\begin{align}
t_1:=T'(0)
&=
-\frac{
2p^2(1-\beta_d)(1-c_s)(1-\beta_d c_s)
}{
D_pD_\beta
},
\label{eq:tracking-slope}\\
t_2:=T''
&=
\frac{
2p^2(1-\beta_d)^2(1-c_s)
}{
D_pD_\beta
}.
\label{eq:tracking-curvature}
\end{align}

For a fixed normalized disturbance spectrum, define
\begin{equation}
w_1=\operatorname{Re}\langle A,B\rangle_\varPhi,
\qquad
w_2=\|B\|_\varPhi^2.
\label{eq:spectrum-gain-coefficients}
\end{equation}
These coefficients depend on the prescribed spectral
shape and the filter parameters, but not on $\kappa$
or $\sigma_d^2$.

\begin{corollary}
\label{cor:threeregime}
Under the parameter conditions of
Theorem~\ref{thm:global}, suppose that the normalized
disturbance spectrum is fixed independently of
$\kappa$ and $\sigma_d^2$ and carries nonzero power
away from DC. Then $w_1>0$ and $w_2>0$.
For $\kappa\in[0,1]$, define
\begin{equation}
\begin{aligned}
\sigma_{L,\varPhi}^2
&=-\frac{t_1+t_2}{2(w_1+w_2)},\\
\sigma_{H,\varPhi}^2
&=-\frac{t_1}{2w_1}.
\end{aligned}
\label{eq:spectrum-transition-thresholds}
\end{equation}
Then
$0\leq\sigma_{L,\varPhi}^2<\sigma_{H,\varPhi}^2$,
and the unique constrained optimum is
\begin{equation}
\kappa^\star_{\varPhi,[0,1]}
=
\begin{cases}
1,
&0\leq\sigma_d^2\leq\sigma_{L,\varPhi}^2,\\[2pt]
-\dfrac{t_1+2\sigma_d^2w_1}
{t_2+2\sigma_d^2w_2},
&\sigma_{L,\varPhi}^2<\sigma_d^2<\sigma_{H,\varPhi}^2,\\[6pt]
0,
&\sigma_d^2\geq\sigma_{H,\varPhi}^2.
\end{cases}
\label{eq:three-regime-optimum}
\end{equation}
The interior optimal gain decreases strictly with
disturbance power while the spectral shape is fixed.
\end{corollary}

\begin{proof}
Proposition~\ref{prop:transition} gives
$2w_1=V_\varPhi'(0)>0$.
The same non-DC power condition gives
$w_2=\|B\|_\varPhi^2>0$.
Moreover,
\[
T'(1)=t_1+t_2
=
-\frac{
2p^2\beta_d(1-\beta_d)(1-c_s)^2
}{
D_pD_\beta
}
\leq0.
\]
Thus $\sigma_{L,\varPhi}^2\geq0$, and
\[
\sigma_{H,\varPhi}^2-\sigma_{L,\varPhi}^2
=
\frac{t_2w_1-t_1w_2}
{2w_1(w_1+w_2)}
>0.
\]
Since
\[
J_\varPhi'(\kappa)
=
t_1+t_2\kappa
+2\sigma_d^2(w_1+w_2\kappa),
\]
the signs of $J_\varPhi'(1)$ and $J_\varPhi'(0)$,
together with strict convexity, determine the three
regimes. For $s=\sigma_d^2$ in the interior,
\[
\frac{\mathrm{d}}{\mathrm{d}s}
\left(
-\frac{t_1+2sw_1}{t_2+2sw_2}
\right)
=
-\frac{2(w_1t_2-w_2t_1)}
{(t_2+2sw_2)^2}
<0.
\]
\end{proof}

For white disturbances, $\varPhi_\epsilon=1$, the
coefficients weighted by the spectrum admit explicit formulas:
\begin{equation}
V(\kappa)=v_0+2v_1\kappa+v_2\kappa^2,
\label{eq:white-gain}
\end{equation}
where
\begin{equation}
\begin{aligned}
v_0&=\frac{\tau}{1+p},\\
v_1&=\frac{p(1-\beta_d)\tau}
{(1+p)(1-\beta_d p)},\\
v_2&=\frac{2p^2(1-\beta_d)^2}
{(1+\beta_d)(1+p)(1-\beta_d p)}.
\end{aligned}
\label{eq:white-coefficients}
\end{equation}
These coefficients are
$\|A\|_2^2$,
$\operatorname{Re}\langle A,B\rangle_2$,
and $\|B\|_2^2$, respectively.
Partial fraction expansion and geometric summation
give these expressions; Appendix~\ref{app:white-coefficients} provides the
derivation.

\begin{corollary}
\label{cor:white}
For white disturbances, the law with three regimes in
Corollary~\ref{cor:threeregime} holds with
$w_1=v_1$ and $w_2=v_2$.
Writing its thresholds as $\sigma_L^2$ and
$\sigma_H^2$ gives
\[
\sigma_L^2
=
-\frac{t_1+t_2}{2(v_1+v_2)},
\]
and
\begin{equation}
\sigma_H^2
=
-\frac{t_1}{2v_1}
=
\frac{
p(1+p)(1-\beta_d p)(1-c_s)(1-\beta_d c_s)
}{
\tau D_pD_\beta
}.
\label{eq:sdstar}
\end{equation}
Thus the optimum under white disturbances has explicit
coefficients and transition thresholds.
\end{corollary}

\begin{figure}[!t]
\centering
\subfloat[]{%
    \includegraphics[width=\columnwidth]{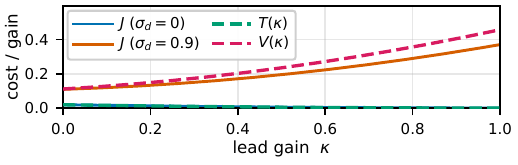}%
    \label{fig:lag_tradeoff}%
}

\subfloat[]{%
    \includegraphics[width=\columnwidth]{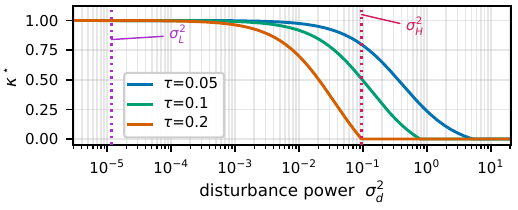}%
    \label{fig:optimal_gain}%
}
\caption{Lag--variance tradeoff under white disturbances
for $\beta_d=0.5$.
(a) Tracking cost $T(\kappa)$, gain under white disturbances
$V(\kappa)$, and objectives at $\sigma_d=0$ and $0.9$,
with $\tau=0.2$ and $\omega_s=0.05$.
(b) Optimal gain under white disturbances versus disturbance power
at $\omega_s=0.03$, for the three indicated update rates.
The curves show the upper-bound, interior, and EMA
regimes. At zero disturbance, the constrained optimum is
$\kappa^\star=1$.
Threshold markers in (b) correspond to $\tau=0.2$.}
\label{fig:lag-variance-law}
\end{figure}

The unconstrained minimizer of the tracking cost is
\[
\kappa_T
=
-\frac{t_1}{t_2}
=
\frac{1-\beta_d\cos\omega_s}{1-\beta_d}
\geq1.
\]
In particular, $\beta_d=0$ gives $\kappa_T=1$
and $\sigma_{L,\varPhi}^2=0$.
The constrained optimum without disturbances on $[0,1]$
is $\kappa^\star=1$.
Fig.~\ref{fig:lag-variance-law} illustrates the
specialization to white disturbances.

For each fixed spectrum carrying nonzero power away from DC,
spectral shape changes the coefficients and transition
thresholds while preserving the quadratic dependence on
lead gain. The explicit white disturbance coefficients
also allow us to quantify the difference in disturbance
transmission between FLL and the EMA with the same DC
delay, as defined in Section~\ref{sec:matched}.

\begin{corollary}
\label{cor:matched-white-gain}
Under the conditions of Proposition~\ref{prop:matched-shape},
let $V_{\mathrm M}(\kappa)$ denote the white disturbance
gain of the matched EMA. Then
\begin{equation}
V_{\mathrm M}(\kappa)=\frac{\tau}{1+p-2p\kappa},
\label{eq:matched-white-gain}
\end{equation}
and, with $V$ as in Eq.~\eqref{eq:white-gain},
\begin{equation}
\begin{aligned}
&V(\kappa)-V_{\mathrm M}(\kappa)\\
&\quad=
\frac{2\kappa p\chi(\kappa)
\bigl[2\kappa p(1-\beta_d)+\tau(1+\beta_d)\bigr]}
{(1+\beta_d)(1+p)(1-\beta_d p)(1+p-2p\kappa)}.
\end{aligned}
\label{eq:matched-white-difference}
\end{equation}
For $\kappa>0$, this difference has the sign of
$\chi(\kappa)$. If $p>\beta_d$, FLL transmits more
white disturbance power below $\kappa_{\mathrm{eq}}$
and less above it, with equality at
$\kappa_{\mathrm{eq}}$.
\end{corollary}
See Appendix~\ref{app:matched-comparison} for the proof.

\section{Experimental Evaluation}\label{sec:experimental-design}\label{sec:results}

\subsection{Evaluation Overview and Common Settings}\label{sec:levels}

We evaluate the analytical gain law and examine how
target filtering affects disturbance transmission,
coupled stability, and task performance.
The evaluation combines numerical consistency checks,
spectral analysis of coupled linear systems, replay
with prescribed disturbances, and RL experiments
involving controlled perturbations and return comparisons.

We evaluate TD3 on Hopper-v5, Walker2d-v5, and
HalfCheetah-v5, and SAC on Hopper-v5 and HalfCheetah-v5.
Training lasts 150,000 environment steps, with
evaluations every 5,000 steps over ten episodes
(Table~\ref{tab:experimental-settings}).

In the RL implementation, FLL updates both target
critics. In every TD3 arm, actor targets use EMA at the base
$\tau$.
TD3 target critic updates occur every two environment
steps, whereas SAC target updates occur every step.
The SAC experiments use the variant with twin target
Q-networks and automatic entropy temperature
adjustment~\cite{haarnoja2018applications}.

The return arms are base EMA, safeguarded FLL with
$\kappa=0.5$ and $\beta_d=0.5$, and nominal lag-matched
EMA. The matched rate follows Eq.~\eqref{eq:tau_matched}
independently of returns. Other training settings
are shared across the return arms. The safeguard in
Section~\ref{sec:safeguard} uses $c_{\max}=1$ for return
experiments and $c_{\max}=100$ for controlled interventions.

Detached replay and the TD3 and SAC disturbance
interventions use $\beta_d=0.5$ throughout.

\begin{table*}[!t]
\centering
\caption{Training and Experimental Settings.
A cell denotes one tested combination of algorithm,
environment, target update rate, lead gain, and
disturbance level. Update rates are measured per
target update tick.}
\label{tab:experimental-settings}
{\footnotesize
\setlength{\tabcolsep}{4.5pt}
\begin{tabular}{lll}
\toprule
\multicolumn{3}{@{}l}{\emph{A. Shared settings and algorithm differences}}\\
\midrule
Setting & TD3 & SAC\\
Hidden layers & \multicolumn{2}{l}{$2\times256$ units, ReLU}\\
Optimizer & \multicolumn{2}{l}{Adam, $3\times10^{-4}$}\\
Batch / replay / discount & \multicolumn{2}{l}{$256$ / $10^{6}$ / $0.99$}\\
Environment warm-up & \multicolumn{2}{l}{5000 steps}\\
Training / evaluation & \multicolumn{2}{l}{150k steps / every 5k, 10 episodes}\\
Actor output & deterministic (tanh scaling) & tanh-squashed Gaussian\\
TD3 policy delay & 2 & ---\\
TD3 target noise / clip / exploration & $0.2/0.5/0.1\times$action scale & ---\\
SAC temperature & --- & auto, target $-\dim(\mathcal{A})$\\
\midrule
\multicolumn{3}{@{}l}{\emph{B. Experiment specific settings}}\\
\midrule
Experiment & Algorithm / environments & Rates, grid, seeds, $c_{\max}$\\
Return stress & TD3 / Hopper & $\tau\in\{.1,.2,.4,.8\}$, 8 seeds/arm/rate, $c_{\max}=1$\\
Main intervention & TD3 / Hopper & $\tau\in\{.1,.2\}$, $m\in\{0,1,2,4,8\}$, 8 seeds/cell, $c_{\max}=100$\\
Cross-env.\ intervention & TD3 / Hopper, Walker2d, HalfCheetah & $\tau=.2$, $m\in\{0,1,2,4,8\}$, 8 seeds/cell, $c_{\max}=100$\\
Standard-rate return & TD3 / Hopper, Walker2d & $\tau\in\{.005,.01,.02,.05\}$, 8 seeds/arm/rate, $c_{\max}=1$\\
Return stress & SAC / Hopper & $\tau\in\{.02,.05,.1,.2\}$, 5 seeds/arm/rate, $c_{\max}=1$\\
SAC intervention & SAC / Hopper, HalfCheetah & $\tau=.05$, $m\in\{0,1,2,4,8\}$, 3 seeds/cell, $c_{\max}=100$\\
Small-$\tau$ intervention & TD3 / Hopper, HalfCheetah & $\tau\in\{.005,.05\}$, $m\in\{0,2,8\}$, 3 seeds/cell, $c_{\max}=100$\\
Small-$\tau$ intervention & SAC / Hopper, HalfCheetah & $\tau=.005$, $m\in\{0,2,8\}$, 3 seeds/cell, $c_{\max}=100$\\
\bottomrule
\end{tabular}}
\end{table*}

\subsection{Numerical Verification of the Analytical Results}\label{sec:verify}

We checked 42 white disturbance configurations with
$\beta_d=0.5$,
$\tau\in\{0.05,0.1,0.2\}$, and a geometric grid of
14 frequencies $\omega_s$ over $[0.005,0.3]$.
Tracking costs were evaluated from the frequency
response and disturbance gains through the discrete
Lyapunov equation. The search located the numerical transition to the
$\kappa=0$ boundary using gain spacing 0.005 over
$[0,1.5]$ and 400 geometrically spaced values of
$\sigma_d$ around the analytical threshold.

The analytical and numerical values of the transition
threshold in $\sigma_d$ for reaching $\kappa=0$
agreed across the 42 configurations, with
$R^2=0.9993$ and a median relative error of 0.7\%.
The closed-form gain under white disturbances
$V(\kappa)$ agreed with its numerical evaluation
to a relative error below $10^{-10}$.
In a separate check of the constrained gain law,
the interior optimum matched continuous minimization
to an absolute error of at most $2.5\times10^{-8}$,
and boundary slope residuals at both transition
thresholds were at most $1.7\times10^{-11}$.
These checks verify the analytical calculations
under the prescribed input model.

\subsection{Coupled Critic--Target Dynamics}\label{sec:results-linear}

To assess coupled stability, we evaluate 1500 synthetic
systems using the transition model in
Section~\ref{sec:coupled}, with 500 systems at each
$\alpha\in\{0.2,0.3,0.4\}$, $\tau=0.05$,
$\beta_d=0$, and 101 gains over $[0,1]$.
Separate families based on finite Markov chains
calibrate these findings, and a matched ensemble
tests increment smoothing.

We construct the synthetic family with whitened features $C=I$ and
\[
C-G=Q\,\operatorname{blkdiag}(B_1,B_2,\ldots)Q^\top,
\]
where $Q$ is an orthogonal basis obtained by sign-corrected Gaussian QR.
When dimension permits, we select rotational blocks
with probability 0.7:
\[
B_i=
\begin{bmatrix}a&-b\\b&a\end{bmatrix},
\quad
a\sim U[-0.15,0.30],\quad b\sim U[0.30,2.20].
\]
Otherwise, real blocks use $a\sim U[0.02,0.50]$.
Dimensions are uniform over $\{2,3,4\}$,
the reward vector is standard Gaussian, and the
ensemble uses seed 7.

For the Markov families, TD moment matrices are
induced by a finite chain and its stationary
distribution, without assuming exact representation
of its value function. State counts are drawn from
$\{8,12,16,20\}$ and feature dimensions from $\{2,3,4\}$.
Let $S$ denote the number of states and $d$
the stationary probability vector. We normalize the rows of a $\mathrm{Gamma}(1,1)$
matrix and smooth it as $0.95P_{\mathrm{MC}}+0.05/S$,
ensuring irreducibility and aperiodicity.
The stationary equations and $\mathbf{1}^\top d=1$
are solved jointly by least squares; no negative
components, clipping, or renormalization occurred.
Gaussian features are orthonormalized by QR.
With $D=\mathrm{diag}(d)$,
$C=\varPhi^\top D\varPhi$ is positive definite, while
$G=\gamma\varPhi^\top DP_{\mathrm{MC}}\varPhi$ need not have full rank.
Whitening applies $C^{-1/2}$ to obtain $C_w=I$;
the unwhitened family retains the original scale.
Each family contains 1000 systems evaluated at
$\alpha\in\{0.2,0.3,0.4\}$, giving 3000 records,
with $\gamma\in\{1,0.99\}$ reported separately.

The smoothing comparison uses the first 500
synthetic systems, all from the $\alpha=0.2$ batch,
at both $\beta_d=0$ and $0.5$; each condition has
346 initially nonstable systems.

The synthetic family tests behavior near the stability boundary;
its transition blocks are not required to correspond to
the TD moment matrices of a finite-state Markov chain.
The primary $\gamma=1$ setting is an undiscounted
spectral construction, and $\gamma=0.99$ provides
a discounted sensitivity comparison.
The reported perturbation spectra are determined by
the transition matrices, independently of the reward
vector or the existence of a finite undiscounted return.

\begin{figure}[!t]
\centering
\includegraphics[width=\columnwidth]{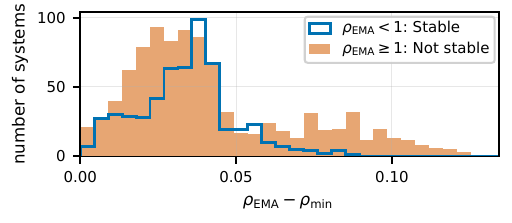}
\caption{Distribution of oracle absolute reductions
in spectral radius over 1500 synthetic systems
with coupled critic and target dynamics.
Gains are selected retrospectively for each system.
Aggregate frequencies are reported in
Table~\ref{tab:linear-diagnostics}.}
\label{fig:fig2}
\end{figure}

The retrospective sweep reduced spectral radii
in 99.6\% of the 1500 synthetic systems;
61.47\% of all systems crossed into stability
(Fig.~\ref{fig:fig2}).
Table~\ref{tab:linear-diagnostics} contrasts these
oracle results with fixed gains.

\begin{figure}[!t]
\centering
\includegraphics[width=\columnwidth]{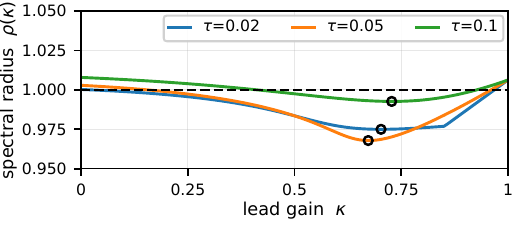}
\caption{Representative coupled spectral radius curves
for a synthetic system at $\alpha=0.2$, using the
unsmoothed $\beta_d=0$ update.
The horizontal reference marks $\rho=1$; open circles
identify the archived grid minima.
Changes in the dominant eigenvalue branch can produce
kinks in the spectral radius curve.
Lead shaping can produce a finite interval of
stabilizing gains whose location depends on $\tau$. This example illustrates
one system in the ensemble.}
\label{fig:representative-stability-band}
\end{figure}

Fixed gains produce a nonmonotone rescue fraction:
among the 950 initially nonstable systems,
$\kappa=0.5$ rescues 94.00\%, compared with
72.53\% at 0.25 and 55.58\% at 0.75.
Fig.~\ref{fig:representative-stability-band}
illustrates a mechanism for this pattern:
the spectral radius enters and then leaves the
stable region as the gain increases.
Changing $\tau$ shifts the stabilizing interval
and preferred gain; individual systems can follow
different trajectories.

The whitened families based on finite Markov chains
show smaller median relative reductions:
1.228\% at $\gamma=1$ and 1.218\% at $\gamma=0.99$,
versus 3.490\% in the synthetic ensemble.
Their EMA baselines are already stable, so these
improvements do not constitute rescue events.

On the matched ensemble of 500 systems,
increasing $\beta_d$ from 0 to 0.5 reduces the
oracle rescue share from 65.4\% to 48.6\%,
the median relative reduction from 2.82\% to 1.74\%,
and the median preferred gain from 0.73 to 0.57.
At $\kappa=0.75$, the rescue fraction falls from
47.0\% to 13.8\%, with a slightly negative mean
relative reduction of $-0.19\%$ despite a positive
median. Thus, both the system construction and
increment smoothing affect the spectral benefits
(Table~\ref{tab:linear-diagnostics}).

\begin{table*}[!t]
\centering
\caption{Linear Diagnostics at $\tau=0.05$ on a Grid
of 101 Gains. Blocks A and B use $\beta_d=0$;
C compares $\beta_d=0$ and $0.5$ on the matched
ensemble of 500 systems.
``Improved'' means $\rho(\kappa)<\rho(0)$;
``drop $>1\%$'' is relative reduction above 1\%;
``rescued'' means crossing from $\rho(0)\geq1$
to $\rho(\kappa)<1$.
Oracle gains minimize each system's spectral radius
retrospectively. All EMA baselines sampled from
finite Markov chains were stable.}
\label{tab:linear-diagnostics}
{\footnotesize
\setlength{\tabcolsep}{5pt}
\begin{tabular}{lcccc}
\toprule
\multicolumn{5}{@{}l}{\emph{A. Fixed gains vs.\ oracle, synthetic ensemble ($n=1500$; nonstable $n=950$)}}\\
\midrule
Gain & Improved \% & Drop $>1\%$ \% & Rescue/all \% & Rescue/nonstable \%\\
\midrule
$.25$ & 99.13 & 47.07 & 45.93 & 72.53\\
$.50$ & 99.40 & 68.47 & 59.53 & 94.00\\
$.75$ & 79.40 & 57.53 & 35.20 & 55.58\\
Oracle & 99.60 & 93.67 & 61.47 & 97.05\\
\midrule
\multicolumn{5}{@{}l}{\emph{B. Finite-state TD comparison (records per family as listed)}}\\
\midrule
Family & $n$ & Improved \% & Drop $>1\%$ \% & Median reduction \%\\
\midrule
Synthetic & 1500 & 99.60 & 93.67 & 3.490\\
Finite-state, $\gamma=1$, whitened & 3000 & 97.80 & 59.43 & 1.228\\
Finite-state, $\gamma=.99$, whitened & 3000 & 97.80 & 58.93 & 1.218\\
Finite-state, $\gamma=1$, unwhitened & 3000 & 96.07 & 3.37 & 0.133\\
\midrule
\multicolumn{5}{@{}l}{\emph{C. Increment smoothing, matched 500-system ensemble ($\beta_d=0$ vs.\ $0.5$)}}\\
\midrule
& \multicolumn{2}{c}{Rescue/all \%} & \multicolumn{2}{c}{Median reduction \%}\\
\cmidrule(lr){2-3}\cmidrule(lr){4-5}
Gain & $\beta_d=0$ & $\beta_d=0.5$ & $\beta_d=0$ & $\beta_d=0.5$\\
\midrule
$.25$ & 36.6 & 30.2 & 0.7 & 0.6\\
$.50$ & 62.0 & 44.6 & 1.6 & 1.1\\
$.75$ & 47.0 & 13.8 & 1.4 & 0.1\\
Oracle & 65.4 & 48.6 & 2.8 & 1.7\\
\bottomrule
\end{tabular}}
\end{table*}

\subsection{Disturbance Transmission under Prescribed Spectra}\label{sec:detached-method}

For detached replay, we use three frozen TD3 trajectories on Hopper
captured from training with EMA at $\tau=0.005$.
We record parameters every 100 environment steps,
giving 1500 replay ticks. One replay tick therefore
corresponds to one snapshot interval, rather than one
target update tick in the original training run.
Shadow outputs never form
TD targets.
Clean and perturbed replays share the same input
trajectory and initial state:
\begin{align}
e_k&=
\bar{\theta}^{(m,s)}_k(\kappa)
-\bar{\theta}^{(0)}_k(\kappa),\\
P_{\mathrm{out}}(\kappa,m)
&=
\frac{1}{TP}\sum_{k=1}^{T}\|e_k\|_2^2.
\label{eq:detached-power}
\end{align}
where $T$ is the number of replay ticks, and $P$ is the dimension of the
replayed parameter vector. We normalize relative gains by the corresponding
$\kappa=0$ condition.
We measure responses using eight independent noise seeds
and four prescribed disturbance amplitudes.
The paired difference isolates the filter response
to injected disturbances, unlike the closed-loop proxy.

We use spectra estimated from parameter increments
on the downsampled capture grid to prescribe the
spectral shape of synthetic colored level disturbances
(Fig.~\ref{fig:spectrum-shape}).
Welch estimates use a Hann window with 256 samples
per segment and are normalized to unit average power.
The archived spectrum comes from the
original coordinate block of the first target critic in one
trajectory. The aggregate spectrum averages
coordinates of the first target critic within each of three
trajectories, then averages across trajectories.
The increment spectrum supplies a prescribed input
shape; it is not identified with the PSD of the latent
level disturbance $\epsilon_k$ in
Section~\ref{sec:decomp}.
We compare each replay with predictions computed
from the same prescribed spectrum.

For colored replay inputs of length $T=1500$,
we interpolate the measured Welch spectrum onto
the real FFT grid using logarithmic frequency and
power coordinates, retaining the measured DC value.
Independent Gaussian coordinate streams of length
$T$ are transformed, multiplied by the square root
of the interpolated spectrum, and transformed back
by the real inverse FFT, without padding or truncation.
One common scalar normalizes the entire array to
unit sample variance.
The corresponding covariance prediction is given below.

\textit{Prediction over a finite window.}
Let $h_j(\kappa)$ denote the impulse response of the
uncapped target filter. For unit-variance white input,
zero initial output difference state, and a replay window
of $T$ ticks, the expected average output noise gain is
\predisplaypenalty=-300%
\begin{equation}
\begin{aligned}
V_T(\kappa)
&=\frac{1}{T}
  \sum_{k=1}^{T}\sum_{j=0}^{k-1}h_j^2(\kappa)\\
&=\sum_{j=0}^{T-1}
  \left(1-\frac{j}{T}\right)h_j^2(\kappa).
\end{aligned}
\label{eq:finite_window_gain}
\end{equation}
\predisplaypenalty=10000
The corresponding relative prediction is
\begin{equation}
G_T(\kappa)=\frac{V_T(\kappa)}{V_T(0)}.
\label{eq:finite_window_relative_gain}
\end{equation}
Table~\ref{tab:detached-validation} uses $T=1500$
and the replay initialization.
For white input, $V_T$ converges to $V$ as $T$ increases.
For colored input,
\[
V_{T,\varPhi}(\kappa)
=\frac1T\sum_{k=1}^{T}
\sum_{i,j=0}^{k-1}
h_i(\kappa)h_j(\kappa)\,r_\varPhi(i-j),
\]
where $r_\varPhi$ is computed by covariance integration
on a fine frequency grid, using the same logarithmic
interpolation in frequency and power as input synthesis
and normalizing to unit spectral mass, so $r_\varPhi(0)=1$.
This expression is exact for the specified autocovariance;
replay approximates it through a finite FFT grid,
circular synthesis, and global sample variance normalization.
Predictions for the archived and aggregate spectra
use this window and initialization.

Measured gains average ratios formed within each trajectory
and noise seed, using its $\kappa=0$ power as denominator.
This differs from the ratio of expected powers in
Eq.~\eqref{eq:finite_window_relative_gain}.
Across all spectra, rates, and gains, the maximum difference
from the ratio of pooled powers with equal cluster weights
was $4\times10^{-6}$.
By linearity, relative gains are independent of disturbance
amplitude; the four amplitudes add no independent replications.

\subsubsection{Replay results}\label{sec:results-shadow}

For white input, accounting for the 1500 replay ticks
reduces the discrepancy at $\tau=0.2$ from
approximately 0.1\% to 0.002\%
(Fig.~\ref{fig:detached-validation}).
The discrepancy for the infinite horizon is
approximately 0.6\% at $\tau=0.05$.
Table~\ref{tab:detached-validation} separates
predictions for the infinite horizon, predictions
over the replay window, and replay measurements.

\begin{figure}[!b]
\centering
\includegraphics[width=\columnwidth]{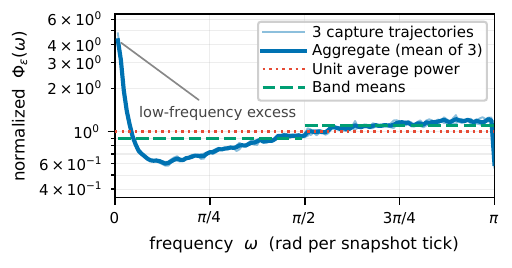}
\caption{Spectra of parameter increments from three
captured trajectories and their mean, used to prescribe
colored replay inputs.
Welch estimates use a Hann window with 256 samples
per segment and are normalized to unit average power.
Frequency is measured per snapshot interval.}
\label{fig:spectrum-shape}
\end{figure}

For colored inputs, the aggregate spectrum is nonflat,
with a narrow excess at the lowest nonzero frequency bin
(Fig.~\ref{fig:spectrum-shape}).
The target update rate during capture training $\tau=0.005$ differs from
the colored shadow filter rate $\tau=0.2$.

At $\kappa=1$, the predicted gain for white input
over the infinite horizon is 4.1111.
For the aggregate spectrum, predictions for the
infinite horizon and replay window are 2.9900
and 2.8827, versus a replay value of 2.9108
(Fig.~\ref{fig:detached-validation}(b)).
Table~\ref{tab:detached-validation} also reports
the archived spectrum separately.
For both prescribed colored spectra, predictions
over the replay window differ from replay by
approximately 1\% at $\kappa=1$.
These comparisons support using spectral information
in the disturbance transmission term: the predictions
capture how the prescribed shape changes relative gain.

\begin{table}[!b]
\centering
\caption{Detached Relative Output Noise Gains.
Within each block, predictions and replay use the same
input spectrum.
Predictions over a finite window use 1500 replay ticks;
gains are normalized by the corresponding $\kappa=0$ value.}
\label{tab:detached-validation}
{\footnotesize\setlength{\tabcolsep}{3.2pt}
\begin{tabular}{lccccc}
\toprule
 & \multicolumn{5}{c}{relative output noise gain $V(\kappa)/V(0)$}\\
\cmidrule(lr){2-6}
Input and quantity & $\kappa=0$ & $\kappa{=}.25$ & $\kappa{=}.50$ & $\kappa{=}.75$ & $\kappa{=}1$\\
\midrule
\multicolumn{6}{@{}l}{\emph{White, shadow $\tau=0.2$}}\\
\quad Infinite horizon & 1.0000 & 1.4444 & 2.1111 & 3.0000 & 4.1111\\
\quad Finite window & 1.0000 & 1.4453 & 2.1129 & 3.0029 & 4.1153\\
\quad Replay & 1.0000 & 1.4453 & 2.1129 & 3.0029 & 4.1152\\
\midrule
\multicolumn{6}{@{}l}{\emph{White, shadow $\tau=0.05$}}\\
\quad Infinite horizon & 1.0000 & 2.1687 & 4.7698 & 8.8036 & 14.2698\\
\quad Finite window & 1.0000 & 2.1781 & 4.7967 & 8.8558 & 14.3553\\
\quad Replay & 1.0000 & 2.1780 & 4.7965 & 8.8553 & 14.3545\\
\midrule
\multicolumn{6}{@{}l}{\emph{Colored, aggregate spectrum; shadow $\tau=0.2$}}\\
\quad Infinite horizon & 1.0000 & 1.2843 & 1.7107 & 2.2793 & 2.9900\\
\quad Finite window & 1.0000 & 1.2692 & 1.6727 & 2.2105 & 2.8827\\
\quad Replay & 1.0000 & 1.2732 & 1.6828 & 2.2286 & 2.9108\\
\midrule
\multicolumn{6}{@{}l}{\emph{Colored, archived spectrum; shadow $\tau=0.2$}}\\
\quad Infinite horizon & 1.0000 & 1.2658 & 1.6646 & 2.1963 & 2.8609\\
\quad Finite window & 1.0000 & 1.2506 & 1.6261 & 2.1267 & 2.7522\\
\quad Replay & 1.0000 & 1.2547 & 1.6365 & 2.1453 & 2.7813\\
\bottomrule
\end{tabular}}
\end{table}

\begin{figure}[!t]
\centering
\subfloat[]{%
    \includegraphics[width=\columnwidth]{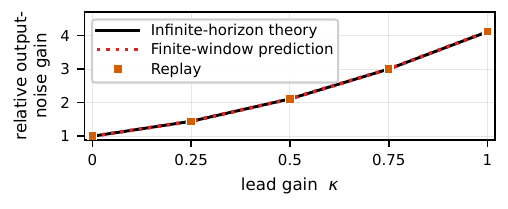}%
    \label{fig:shadow_white}%
}

\subfloat[]{%
    \includegraphics[width=\columnwidth]{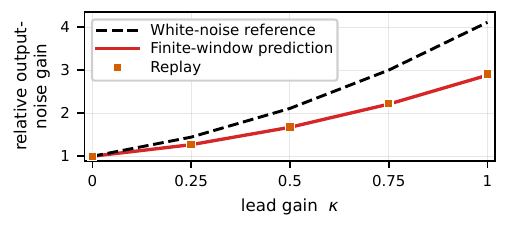}%
    \label{fig:shadow_colored}%
}
\caption{Detached replay on TD3-Hopper.
(a) White input at $\tau=0.2$: infinite-horizon theory,
prediction over the replay window, and measurements.
(b) Aggregate colored spectrum: prediction and replay,
with infinite-horizon white theory as the dashed
reference.
Measurements use three frozen trajectories and eight
noise seeds. Four amplitudes rescale these measurements
without adding independent replications.
The 95\% bootstrap intervals obtained by resampling
clusters are narrower than the markers.}
\label{fig:detached-validation}
\end{figure}

\subsection{Closed-Loop Responses to Controlled Disturbances}\label{sec:protocol}

We next examine how disturbance transmission interacts with learning
feedback through controlled TD3 and SAC interventions.

At each target update tick, we add independent
coordinate-wise noise only to the online parameter
vector read by the two target filters for the critics:
\begin{equation}
\xi_k\sim\mathcal N(0,m^2s_0^2I).
\label{eq:noise-injection}
\end{equation}
We do not directly perturb online networks, optimizers,
or the TD3 actor target. We use an independent random
generator for the injection and pair all other sources
of randomness with the $m=0$ control.

For each run, we calibrate the reference scale over
the first 2000 target ticks without injection and then hold it fixed:
\begin{equation}
s_0^2=
\frac{1}{2000P}\sum_{k=1}^{2000}
\|\theta_k-\theta_{k-1}\|_2^2,
\label{eq:noise-calibration}
\end{equation}
where $P$ is the parameter dimension of one critic.
A separate reference scale $s_0$ is calibrated
for each critic in each run.
This calibration period is separate from the
environment warm-up in Table~\ref{tab:experimental-settings}.

Consequently, a common multiplier $m$ defines a relative
intervention and need not represent the same absolute
injected disturbance variance across lead gains.
The resulting preferred gain curve describes this
protocol with separate calibration for each gain; it is not an
estimate of $\arg\min_\kappa J_\varPhi(\kappa;\sigma_d)$
at a common absolute disturbance power.

\textit{Response estimation.} 
At each target update tick, we define the unnormalized
parameter discrepancy as the mean Euclidean distance
for the two critics,
\begin{equation}
E_\theta(t)
=
\frac{1}{2}\sum_{c=1}^{2}
\left\|\theta_t^{(c)}-\bar{\theta}_t^{(c)}\right\|_2,
\label{eq:tracking-discrepancy}
\end{equation}
where each parameter vector concatenates the parameters
of one critic.
For each run, let $T_{\mathrm{end}}$ be its largest
recorded environment step. Within each cell, we take
each seed's median using records at environment steps
$\ge T_{\mathrm{end}}/2$, then the interquartile mean
(IQM) across seeds:
\begin{equation}
\tilde{E}_\theta(\kappa,m)
=
\operatorname{IQM}_{\mathrm{seed}}
\left[
\operatorname{median}_{t\in\mathrm{back\ half}}
E_\theta(t;\kappa,m)
\right].
\label{eq:tracking-aggregation}
\end{equation}
The response regression uses
$\Delta y_m=\tilde{E}_\theta^2(\kappa,m)
-\tilde{E}_\theta^2(\kappa,0)$:
\begin{equation}
\operatorname{slope}(\kappa)
=
\frac{
\sum_{m\in\mathcal M_{\mathrm{fit}}(\kappa)}
x_m\Delta y_m
}{
\sum_{m\in\mathcal M_{\mathrm{fit}}(\kappa)}
x_m^2
},
\qquad x_m=(ms_0)^2.
\label{eq:response-slope}
\end{equation}
For response fitting, $s_0$ in $x_m$ is the IQM
across seeds of the first critic's calibration
scales in that cell.
We aggregate the calibration scale and tracking discrepancies
across seeds before squaring, and recompute these
aggregations in every bootstrap replicate.
The relative response is
$\hat G(\kappa)=
\operatorname{slope}(\kappa)/\operatorname{slope}(0)$.
Because squaring follows aggregation, this quantity
is a closed-loop response proxy rather than an
unbiased filter output variance estimate.

For response fitting, TD error variance is the
minibatch sample variance with Bessel correction
of $\delta_1=q_1(o,a)-y$, where $q_1$ is the first
online critic, $o$ and $a$ are the sampled observation
and action, and $y$ is the TD target.
Every 2000 environment steps, we log the variance
from the most recent critic update.
We take the median using records at environment steps
$\ge T_{\mathrm{end}}/2$, then the IQM across seeds,
matching the aggregation of the tracking statistic.
The instability diagnostic in
Fig.~\ref{fig:instability-map} instead uses the
separately specified rule for individual seeds.

Response fitting excludes cells whose TD-error variance
reaches 100, tracking statistic exceeds 25 times the
baseline at the same gain, or cap activation exceeds
0.10. A divergent baseline without injection excludes
the entire gain column.
The cap gate is inactive in the recorded
$c_{\max}=100$ interventions, and excluded cells
remain in the stability diagnostics.

For each gain, $\mathcal M_{\mathrm{fit}}(\kappa)$
contains the admissible positive intervention levels.
A slope requires an admissible baseline and at least
two distinct positive levels; the $\kappa=0$ normalizer
must satisfy the same requirements.
A response based on one positive level is treated
as a ratio from that level and excluded from the
primary comparison of slopes fitted across
multiple levels.

We summarize agreement between the empirical and
predicted relative responses using the mean absolute
relative error over the admissible positive gains:

\begin{equation}
\operatorname{MARE}
=
\frac{1}{|\mathcal{K}_{+}|}
\sum_{\kappa\in\mathcal{K}_{+}}
\frac{\bigl|\hat G(\kappa)-G_{\mathrm{pred}}(\kappa)\bigr|}
     {G_{\mathrm{pred}}(\kappa)},
\label{eq:closedloop-relative-error}
\end{equation}
where $\mathcal{K}_{+}$ contains the positive gains
with both responses defined under the support rule,
excluding the normalizer at $\kappa=0$.
The prediction $G_{\mathrm{pred}}(\kappa)=V(\kappa)/V(0)$
uses the uncapped white input model at the
intervention's target update rate and increment
smoothing coefficient. MARE is reported as a percentage.

The 95\% percentile bootstrap intervals use
$B=10000$ paired resamples of seeds, shared across
gains and intervention levels within each environment
and independent across environments.
Every replicate recomputes the aggregations, masks,
fits, and admissible set $\mathcal K_+^{(b)}$,
so the gains entering MARE can change.
An inadmissible normalizer makes relative responses
unavailable; an empty admissible set makes MARE
unavailable. Neither is assigned zero.
Intervals use computable replicates, whose counts
are reported with the results.

\textit{Empirical gain selection.}
The empirical preferred gain minimizes
$\tilde{E}_\theta(\kappa,m)$ over
$\mathcal K=\{0,0.25,0.5,0.75,1\}$,
using gains with TD-error variance below 100.
Ties select the lowest gain; an empty set yields
no candidate. SAC uses the same rule:

\begin{equation}
\hat\kappa_{\mathrm{SAC}}(m)
=\arg\min_{\kappa\in\mathcal K_{\mathrm{adm}}(m)}
\tilde{E}_\theta(\kappa,m),
\label{eq:sac-selector}
\end{equation}
where $\mathcal K_{\mathrm{adm}}(m)$ contains gains
below the variance ceiling.
Selection uses Eq.~\eqref{eq:tracking-aggregation}
without baseline differencing, squaring, or normalization.
Response fitting in Eq.~\eqref{eq:response-slope}
additionally applies the tracking and cap gates.

Gain selection measures parameter discrepancy,
whereas the analytical criterion measures target
error relative to latent drift.
For $\theta=s+\epsilon$, these errors are
$(I-H)s+(I-H)\epsilon$ and $(H-I)s+H\epsilon$,
respectively, where $H$ is the uncapped target
filter and $I$ is the identity.
The separate intervention enters through $H$,
and learning feedback can alter the online trajectory.
The selected gain therefore provides a directional
comparison with Eq.~\eqref{eq:Jphi}, rather than
an estimate of the optimum for latent drift.

\subsubsection{TD3 Hopper responses and instability}\label{sec:results-inject}

\begin{figure}[!t]
\centering
\subfloat[]{%
    \includegraphics[width=\columnwidth]{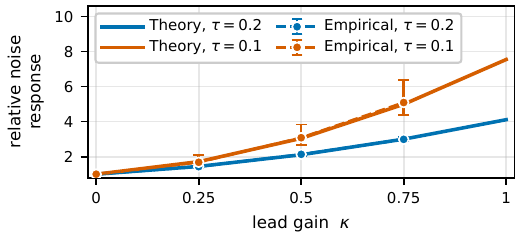}%
    \label{fig:fig5a}%
}

\subfloat[]{%
    \includegraphics[width=\columnwidth]{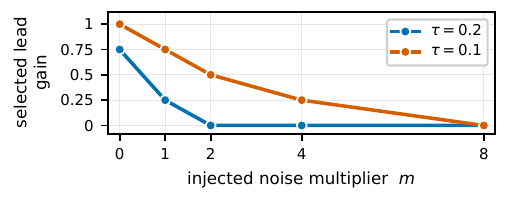}%
    \label{fig:fig5b}%
}
\caption{TD3-Hopper interventions.
(a) Predicted and empirical relative responses at
$\tau=0.1$ and $0.2$; every 95\% interval uses
10000 computable paired bootstrap replicates.
(b) Empirical preferred gains under the calibrated
protocol. The horizontal axis is the injection
multiplier, not a common absolute disturbance power.
Response curves end at $\kappa=0.75$ because
$\kappa=1$ has an inadmissible baseline at $\tau=0.2$
and only one admissible positive level at $\tau=0.1$.}
\label{fig:closed-loop-intervention}
\end{figure}

Fig.~\ref{fig:closed-loop-intervention} reports
the TD3-Hopper intervention at $\tau=0.1$ and $0.2$.
At $\kappa=0.5$, theoretical and empirical relative
responses are 2.11 and 2.13 for $\tau=0.2$,
and 3.05 and 3.08 for $\tau=0.1$.
The uncertainty intervals are wider at $\tau=0.1$.

Learner instability limits the admissible region of large gains.
At $\tau=0.2$, $\kappa=1$ already has TD-error
variance of order $10^4$--$10^5$ without injection,
so the gates exclude the entire gain column.
At $\tau=0.1$, the $\kappa=1$ response fit retains
one admissible positive disturbance level after
gating, so the support rule for multiple levels leaves no
primary estimate at that cell. In bootstrap resamples
the $\tau=0.1$ $\kappa=1$ fit satisfies the support
rule in only 4.6\% of replicates; the empirical
curves therefore end at $\kappa=0.75$ for both rates.

\begin{figure}[!t]
\centering
\includegraphics[width=\columnwidth]{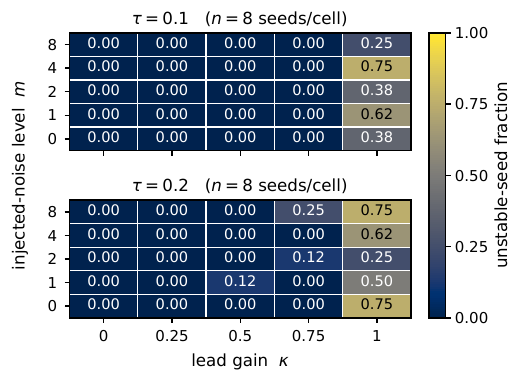}
\caption{Seed instability fractions for TD3 on Hopper
at $\tau=0.1$ and $0.2$, with eight seeds per cell.
A seed is unstable when its median TD error variance
using records at environment steps
$\ge T_{\mathrm{end}}/2$ is at least 100, where
$T_{\mathrm{end}}$ is that run's last recorded
environment step.
Cells show fractions on a 0--1 scale, with rows for
$m$ and columns for $\kappa$.
All tested cells are retained.}
\label{fig:instability-map}
\end{figure}

The instability map in
Fig.~\ref{fig:instability-map} retains all tested cells.
It flags a seed when its median TD error variance
using records at environment steps
$\ge T_{\mathrm{end}}/2$ is at least 100.
These fractions for individual seeds use a different criterion
from the response fitting gates for each cell. The response
comparison uses the admissible closed-loop response
proxy defined above.

For gain selection under the variance criterion defined
above, we define $m^\star$ as the
first tested injection level at which the gain minimizing
parameter discrepancy reaches zero.
The gain need not remain zero at larger injections.
For $m=[0,1,2,4,8]$, the sequences of minimizing gains are
$[0.75,0.25,0,0,0]$ at $\tau=0.2$ and
$[1,0.75,0.5,0.25,0]$ at $\tau=0.1$.
The corresponding bootstrap modal transitions are
$m^\star=2$ with frequency 0.880 and
$m^\star=8$ with frequency 0.997.
These frequencies use all $B=10000$ replicates
paired by seed, including those whose argmin never
reaches zero on the tested grid.

Under the calibrated protocol, the gain minimizing
parameter discrepancy moves toward EMA as injection
increases and remains nonzero without injection,
in directional agreement with the analytical tradeoff.
The observed transitions depend on the tested grid;
without separate identification of drift amplitude
and background disturbance power, they do not
estimate the optimum for latent drift or the
analytical disturbance thresholds.

\begin{table*}[!t]
\centering
\caption{TD3 Interventions at $\tau=0.2$, with Eight
Seeds per Cell. Responses are normalized by the
$\kappa=0$ slope; preferred gains are ordered by
$m=[0,1,2,4,8]$. MARE follows
Eq.~\eqref{eq:closedloop-relative-error}.
The 95\% intervals use paired bootstrap resampling
of seeds and each replicate's admissible support.
All MARE intervals, including the pooled interval,
use 10000 computable replicates.
The Walker2d $\kappa=0.5$ response is computable in
9706 of 10000 replicates.
``---'' indicates an inadmissible baseline or
insufficient support for fitting multiple levels.}
\label{tab:crossenv}
{\footnotesize
\setlength{\tabcolsep}{4.5pt}
\renewcommand{\arraystretch}{1.08}
\begin{tabular}{l*{6}{c}l}
\toprule
Environment &
\multicolumn{5}{c}{Empirical relative response $\hat G(\kappa)$} &
\shortstack{MARE (\%)\\95\% CI} &
\shortstack{Gain sequence\\minimizing discrepancy}\\
\cmidrule(lr){2-6}
& $0$ & $.25$ & $.50$ & $.75$ & $1$ & &\\
\midrule
Hopper & 1.00 & 1.43 & 2.13 & 2.99 & --- & 0.83 [0.529, 4.701] & $[.75,.25,0,0,0]$\\
Walker2d & 1.00 & 1.43 & 2.11 & --- & --- & 0.34 [0.231, 5.443] & $[.75,.25,0,0,0]$\\
HalfCheetah & 1.00 & 1.42 & 2.06 & 2.97 & 4.03 & 1.78 [0.467, 4.697] & $[1,1,.5,0,0]$\\
\bottomrule
\end{tabular}}
\end{table*}

\subsubsection{Evaluation across environments and algorithms}\label{sec:results-multienv}

At $\tau=0.2$, TD3 yields MARE values of 0.83\%,
0.34\%, and 1.78\% on Hopper, Walker2d, and HalfCheetah,
with transitions to zero gain at $m^\star=2,2,4$
(Table~\ref{tab:crossenv}).
As an aggregate diagnostic, pooled MARE summarizes
the three environment estimates over their respective
admissible supports, using equal weights. All estimates
are recomputed in every bootstrap replicate and are
computable in all 10000 replicates, giving a pooled
estimate of $0.99\%$ with a 95\% interval of
$[0.829\%,3.616\%]$.
The retained responses show a common trend across
environments, with small point errors and appreciable
uncertainty in the bootstrap intervals.

The admissible response fitting support differs across environments:
HalfCheetah retains all five gains and four positive
disturbance levels, whereas Hopper loses the
$\kappa=1$ column to its inadmissible baseline without injection and the
$(\kappa,m)=(0.75,8)$ cell,
and Walker2d loses $m=1,4,8$ at
$\kappa=0.75$, leaving one positive disturbance level;
the support rule for multiple levels therefore leaves no
primary estimate for the Walker2d fit at high gain.

\begin{figure}[!t]
\centering
\subfloat[]{%
    \includegraphics[width=0.49\columnwidth]{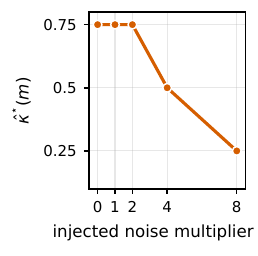}%
    \label{fig:fig9a}%
}\hfill
\subfloat[]{%
    \includegraphics[width=0.49\columnwidth]{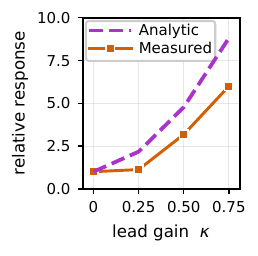}%
    \label{fig:fig9b}%
}
\caption{SAC-HalfCheetah interventions at $\tau=0.05$,
with three seeds per cell.
(a) Empirical preferred gain from Eq.~\eqref{eq:sac-selector}.
(b) Predicted and measured relative responses
(MARE approximately 38\%); $\kappa=1$ is excluded
from response fitting by the stability gate.}
\label{fig:sac-intervention}
\end{figure}

With SAC at $\tau=0.05$, Hopper and HalfCheetah use
three seeds per cell, or 75 runs per environment.
The empirical preferred gain decreases from $0.75$
toward $0.25$ without reaching zero within $m\leq8$.
MARE is approximately 38\% in the HalfCheetah comparison
shown in Fig.~\ref{fig:sac-intervention} and 48\% in Hopper,
indicating weaker quantitative agreement than in TD3.
The two panels report the separate diagnostics for gain selection and
response defined above,
with inadmissible gains excluded from response fitting.
At $\tau=0.005$, the intervention does not resolve
the predicted slope law.

\subsection{Return Comparisons and Safeguard Activation}\label{sec:results-return}

We finally assess task performance and examine safeguard activation
to interpret the behavior of the practical updater.

\subsubsection{Return statistics}

For the RL performance comparisons, we report IQM
returns with bootstrap confidence
intervals~\cite{henderson2018,agarwal2021}. A seed's
final return is the mean of its last five evaluations.
For the comparison between safeguarded FLL and nominal
lag-matched EMA, we define
\[
z_{\tau,i}
=
\frac{R_{\mathrm{FLL},\tau,i}
-R_{\mathrm{M},\tau,i}}{s_\tau},
\qquad
d_{\mathrm{pool}}=\frac1N\sum_{\tau,i}z_{\tau,i},
\]
where $R_{\mathrm{FLL},\tau,i}$ and $R_{\mathrm{M},\tau,i}$
are their final returns, $s_\tau$ is the standard deviation of the
pooled returns across seeds from both arms at that rate.
A stratified paired bootstrap resamples seed pairs
within each rate and recomputes $s_\tau$ in every
replicate. We use 20,000 replicates and a 90\%
percentile interval.
The primary practical similarity margin is
$\pm0.5$ SD, an engineering tolerance for this
comparison; $\pm0.25$ and $\pm0.75$ SD assess
sensitivity to that choice.
These margins are not established equivalence
bounds for RL returns.

\subsubsection{Returns at stress and standard update rates}

\begin{figure}[t]
\centering
\subfloat[]{%
    \includegraphics[width=\columnwidth]{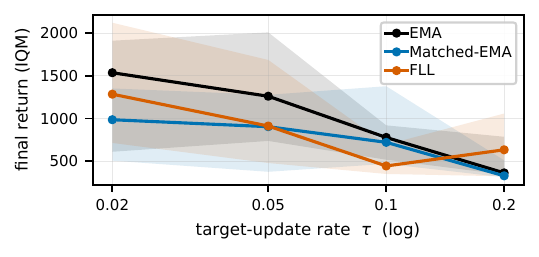}%
    \label{fig:fig3b}%
}

\subfloat[]{%
    \includegraphics[width=\columnwidth]{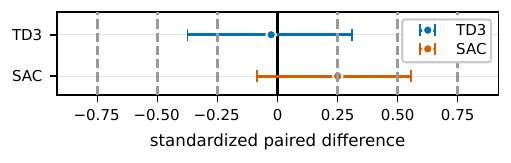}%
    \label{fig:fig3c}%
}
\caption{Safeguarded return comparisons at
$\kappa=0.5$ and $\beta_d=0.5$.
(a) SAC-Hopper: final return IQM and 95\% bootstrap
intervals over five seeds per arm and rate.
(b) Safeguarded FLL versus nominal lag-matched EMA:
pooled standardized paired differences and 90\%
stratified paired bootstrap intervals.
Practical similarity margins are $\pm0.5$ SD (primary)
and $\pm0.25,\pm0.75$ SD (sensitivity).
TD3-Hopper returns appear in
Table~\ref{tab:return-results}, Block A.}
\label{fig:fig3}
\end{figure}

Table~\ref{tab:return-results}, Block A, reports
TD3-Hopper returns at
$\tau\in\{0.1,0.2,0.4,0.8\}$.
Method orderings vary with the update rate.
Against nominal lag-matched EMA, safeguarded FLL has
a pooled standardized paired difference of $-0.0271$,
with a 90\% interval of $[-0.3754,+0.3107]$
(Fig.~\ref{fig:fig3}(b)).
The interval supports pooled practical similarity
under the primary $\pm0.5$ SD margin but extends
beyond the tighter $\pm0.25$ SD margin.

SAC on Hopper uses five seeds at each of
$\tau\in\{0.02,0.05,0.1,0.2\}$
(Fig.~\ref{fig:fig3}(a)).
Its pooled standardized paired difference is $+0.2503$,
with a 90\% interval of $[-0.0867,+0.5540]$.
This interval lies within $\pm0.75$ SD but not
$\pm0.5$ SD, leaving the primary comparison
of practical similarity inconclusive.

At standard TD3 rates
$\tau\in\{0.005,0.01,0.02,0.05\}$,
Block B reports Hopper and Walker2d results with
eight seeds per cell and $\kappa=0.5$.
Nominal lag-matched EMA has smaller $E_\theta$
than safeguarded FLL throughout these settings,
while return orderings vary.

A retrospective gain sweep reduces $E_\theta$ by
approximately 12\%--28\% relative to base EMA;
this is an oracle discrepancy diagnostic.

With collapse defined as final return below $q$
times the run's peak, method orderings change across
$q\in\{0.4,0.5,0.6\}$, with differences of one to
three seeds out of eight.

\begin{table*}[t]
\centering
\caption{Return Results: IQM and 95\% Bootstrap Intervals
over Eight Seeds per Cell, with FLL Gain $\kappa=0.5$.
M denotes nominal lag-matched EMA
(Eq.~\eqref{eq:tau_matched}).
Descriptive collapse fractions and $E_\theta$ use EMA/M/FLL order;
collapse means final return below half the run's peak.
Block A: TD3-Hopper stress rates.
Block B: standard rates on TD3 Hopper and Walker2d,
with parameter discrepancy $E_\theta$.}
\label{tab:return-results}
{\footnotesize
\setlength{\tabcolsep}{3.4pt}
\begin{tabular}{lccccc}
\toprule
\multicolumn{6}{@{}l}{\emph{A. TD3-Hopper stress rates}}\\
\midrule
$\tau$ & EMA IQM [CI] & Nominal M [CI] & FLL IQM [CI] & Collapse (E/M/F)\\
\midrule
.1 & 699 [414,1489] & 793 [576,1178] & 1319 [481,2082] & .25/.12/.12\\
.2 & 628 [428,876] & 395 [334,710] & 331 [314,537] & .12/.75/.50\\
.4 & 361 [322,611] & 429 [280,604] & 511 [315,704] & .62/.62/.38\\
.8 & 387 [161,657] & 319 [119,735] & 153 [23,310] & .75/.88/1.00\\
\midrule
\multicolumn{6}{@{}l}{\emph{B. Standard update rates (fixed $\kappa=.5$)}}\\
\midrule
Env. & $\tau$ & EMA IQM [CI] & Nominal M [CI] & FLL IQM [CI] & Collapse (E/M/F); $E_\theta$ (E/M/F)\\
\midrule
Hopper & .005 & 752 [422,1137] & 555 [356,877] & 481 [323,685] & .250/.250/.125; .477/.299/.394\\
Hopper & .01 & 507 [354,861] & 1177 [736,1349] & 825 [388,1888] & .125/.250/.250; .287/.211/.262\\
Hopper & .02 & 642 [359,1310] & 820 [355,1379] & 965 [738,1247] & .250/.375/.125; .206/.147/.171\\
Hopper & .05 & 488 [304,1100] & 1146 [672,1650] & 884 [506,1872] & .125/.250/.125; .130/.089/.095\\
Walker2d & .005 & 540 [465,648] & 896 [557,1206] & 740 [500,841] & .125/.000/.125; .454/.323/.427\\
Walker2d & .01 & 669 [522,871] & 718 [456,1010] & 872 [683,1041] & .000/.250/.125; .320/.232/.290\\
Walker2d & .02 & 647 [558,795] & 649 [500,997] & 779 [634,957] & .125/.000/.125; .227/.169/.189\\
Walker2d & .05 & 871 [473,1608] & 719 [447,943] & 1036 [685,1549] & .000/.000/.000; .146/.100/.107\\
\bottomrule
\end{tabular}}
\end{table*}

\subsubsection{Safeguard activation and diagnostic limits}\label{sec:results-safeguard}

To interpret the return comparisons, we measure safeguard
activation in three diagnostic TD3-LLTN runs with
$\kappa=0.5$, $\beta_d=0.5$, and $c_{\max}=1$.
Each Table~\ref{tab:safeguard-results} entry
averages six fractions, one per target critic
in each run, with all update ticks as denominators.
These measurements are separate from the return
comparisons using eight seeds.

Activation is approximately 96\%--100\% at
$\tau=0.005,0.05,0.1$ and zero at
$\tau=0.2,0.4,0.8$.
The practical updater therefore frequently enters
the nonlinear regime at the measured small rates.
No cap activations were recorded in the controlled
interventions with $c_{\max}=100$, so their target
updates follow the uncapped recursion.
Frequent activation also prevents attributing
a return difference solely to uncapped transfer
shaping at equal DC delay.

\begin{table}[!t]
\centering
\caption{Safeguard Activation for TD3-LLTN with
$\kappa=0.5$, $\beta_d=0.5$, and $c_{\max}=1$.
Each entry averages six fractions from three seeded
diagnostic runs with two target critics per run.
Each fraction uses all update ticks of its critic
as the denominator.}
\label{tab:safeguard-results}
{\footnotesize
\setlength{\tabcolsep}{4pt}
\begin{tabular}{lcccccc}
\toprule
Environment & $\tau=.005$ & $.05$ & $.1$ & $.2$ & $.4$ & $.8$\\
\midrule
Hopper & 1.000 & 0.996 & 0.969 & 0.000 & 0.000 & 0.000\\
Walker2d & 1.000 & 0.999 & 0.961 & 0.000 & 0.000 & 0.000\\
HalfCheetah & 1.000 & 1.000 & 0.998 & 0.000 & 0.000 & 0.000\\
\bottomrule
\end{tabular}}
\end{table}

\section{Discussion and Conclusion}\label{sec:discussion-conclusion}

Within the uncapped FLL family, the criterion
balances tracking error against disturbance
transmission. Under the stated conditions,
spectra with nonzero power away from DC yield
a strictly convex objective and a constrained
gain law with three regimes, with explicit
white disturbance coefficients.
Detached replay supports the transmission
predictions and their dependence on spectral shape.

Coupled experiments reveal how these filter
properties interact with learning.
Oracle spectral improvements are smaller in
the stable families based on finite Markov chains
and decrease with increment smoothing on the
matched ensemble.
Under the calibrated protocol, TD3 interventions
show the preferred gain moving toward EMA as
injection increases; SAC shows weaker quantitative
agreement.
Safeguarded FLL shows no consistent return advantage
over nominal lag-matched EMA; separate diagnostics
show frequent safeguard activation at small rates.

The analysis assumes sinusoidal drift and locally
stationary disturbances; empirical increment
spectra combine drift and stochastic components.
The RL evidence covers finite horizons, seeds,
and tasks. Online estimation of drift and spectra,
target shaping in function space, and longer
evaluations remain future directions~\cite{piche2023,asadi2024}.
The gain law and layered experiments provide
an analytical basis for evaluating target updates
through tracking error and disturbance transmission.

\section*{Acknowledgments}
This paper was supported in part by the National Natural Science Foundation of China for Distinguished Young Scholars under Grant 62125303; by the National Natural Science Foundation of China--``Qisun Ye'' Science Foundation under Grant U2441243; by the National Natural Science Foundation of China under Grant 62573165 and Grant 62521005; by the Natural Science Foundation of Heilongjiang Province under Grant FG2025F001; and by the Fundamental and Interdisciplinary Disciplines Breakthrough Plan of the Ministry of Education of China under Grant JYB2025XDXM206.

\FloatBarrier
\appendix

\section{White Disturbance Coefficients via Geometric Series Sums}\label{app:white-coefficients}

Let $p=1-\tau\in(0,1)$ and $0\leq\beta_d<1$.
For $p\neq\beta_d$, define $F_a(z)=(1-az^{-1})^{-1}$.
Geometric summation gives
$\langle F_a,F_b\rangle_2=1/(1-ab)$ for real
$|a|,|b|<1$.
Since $A=\tau F_p$,
\begin{equation}
\|A\|_2^2=\frac{\tau^2}{1-p^2}=\frac{\tau}{1+p}.
\label{eq:app-v0}
\end{equation}
Partial fractions give
\begin{equation}
\begin{aligned}
B&=p(1-\beta_d)(\alpha F_p+\gamma F_{\beta_d}),\\
\alpha&=\frac{p-1}{p-\beta_d},
\qquad \gamma=\frac{1-\beta_d}{p-\beta_d}.
\end{aligned}
\label{eq:app-pf}
\end{equation}
Applying the same inner product identity yields
\begin{align}
\operatorname{Re}\langle A,B\rangle_2
&=\tau p(1-\beta_d)
\left[\frac{\alpha}{1-p^2}
+\frac{\gamma}{1-p\beta_d}\right]\nonumber\\
&=\frac{p(1-\beta_d)\tau}{(1+p)(1-p\beta_d)},
\label{eq:app-v1}\\
\|B\|_2^2
&=p^2(1-\beta_d)^2
\left[\frac{\alpha^2}{1-p^2}
+\frac{2\alpha\gamma}{1-p\beta_d}
+\frac{\gamma^2}{1-\beta_d^2}\right]\nonumber\\
&=\frac{2p^2(1-\beta_d)^2}
{(1+\beta_d)(1+p)(1-p\beta_d)}.
\label{eq:app-v2}
\end{align}
Substitution into $V(\kappa)=\|A+\kappa B\|_2^2$
gives Eqs.~\eqref{eq:white-gain} and
\eqref{eq:white-coefficients}.
The final coefficients are continuous at $p=\beta_d$,
where they follow by taking $\beta_d\to p$.

\section{Proofs for the Comparison at Matched DC Delay}\label{app:matched-comparison}

\emph{Proof of Proposition~\ref{prop:matched-shape}.}
Write $q=z^{-1}$ and
\[
N_{\mathrm F}
=\tau(1-\beta_d q)
+\kappa p(1-\beta_d)(1-q).
\]
Subtracting $H_{\mathrm M}$ from
Eq.~\eqref{eq:fll-rational} over a common denominator
gives the numerator
\begin{align*}
&N_{\mathrm F}D_{\mathrm M}
-\tau(1-pq)(1-\beta_d q)\\
&\qquad=\kappa p\bigl[p-\beta_d
-\kappa p(1-\beta_d)\bigr](1-q)^2.
\end{align*}
This proves Eq.~\eqref{eq:matched-transfer-difference}.
At $z=1$, the denominator is
$\tau^2(1-\beta_d)>0$, while
$(1-\mathrm{e}^{-\mathrm{j}\omega})^2=O(\omega^2)$.
For $\kappa>0$, identical transfer functions require
and are implied by $\chi(\kappa)=0$.
Its unique root is positive exactly when $p>\beta_d$;
it is at most one because
$\beta_d(1-p)\geq0$.
\hfill$\square$

\medskip
\emph{Proof of Corollary~\ref{cor:matched-white-gain}.}
The matched EMA pole is
$p_{\mathrm M}=p(1-\kappa)/(1-p\kappa)\in[0,1)$,
and its update rate is $\tau'=\tau/(1-p\kappa)$.
The squared impulse response sum therefore gives
\[
V_{\mathrm M}
=\frac{(\tau')^2}{1-p_{\mathrm M}^2}
=\frac{\tau}{1+p-2p\kappa}.
\]
Subtracting this expression from
Eqs.~\eqref{eq:white-gain}--\eqref{eq:white-coefficients}
and collecting terms yields
Eq.~\eqref{eq:matched-white-difference}.
For $\kappa>0$, all factors other than $\chi(\kappa)$
are positive: in particular,
$1+p-2p\kappa\geq1-p=\tau>0$.
The sign statements follow.
\hfill$\square$

\end{document}